\documentclass{midl} % Include author names

\usepackage{mwe} % to get dummy images

\usepackage{xcolor}
\jmlrSuppressPackageChecks
\usepackage{tabularx}
\usepackage{array}
\usepackage{booktabs}
\usepackage{graphicx}
\usepackage{float}

\jmlrvolume{-- Under Review}
\jmlryear{2027}
\jmlrworkshop{Full Paper -- MIDL 2027 submission}
\editors{Under Review for MIDL 2027}

\title[Unpaired 3D MRI for X-Ray Representation Learning]{RADIANT: Unpaired 3D MRI Supervision for X-Ray Representation Learning}

\midlauthor{\Name{Anna Curto-Vilalta\nametag{$^{1,2}$}} \orcid{1111-2222-3333-4444} \Email{anna.curto-vilalta@tum.de}\\
\Name{Amna Gillani\nametag{$^{1,2}$}} \Email{amna.gillani@tum.de}\\
\Name{R{\"u}diger von Eisenhart-Rothe\nametag{$^{1}$}} \Email{eisenhart@tum.de}\\
\Name{Daniel Rueckert\nametag{$^{2,3}$}} \Email{daniel.rueckert@tum.de}\\
\Name{Florian Hinterwimmer\nametag{$^{1,2}$}} \Email{florian.hinterwimmer@tum.de}\\
\addr $^{1}$ Department of Orthopaedics and Sports Orthopaedics, School of Medicine and Health, TUM University Hospital, Technical University of Munich, Munich, Germany \\
\addr $^{2}$ Chair for AI in Healthcare and Medicine, Technical University of Munich and TUM University Hospital, Munich, Germany \\
\addr $^{3}$ Department of Computing, Imperial College London, London, UK
}

\begin{document}

\maketitle
\begin{abstract}
X-rays compress three-dimensional anatomy into two-dimensional projections, limiting available structural information. We investigate whether unpaired 3D MRI can supervise a 2D X-ray encoder despite appearance and dimensionality differences. We introduce RADIANT, a cross-modal pretraining framework with a projection bridge that learns multiple depth-attended 2D feature projections from MRI volumes and aligns them with X-rays using anatomy-conditioned prototype banks, multiple-instance contrastive learning, and prototype centroid alignment. After pretraining, only the X-ray encoder is retained. We pretrain on 95,428 musculoskeletal X-rays and 43,924 MRI volumes and evaluate frozen representations on seven downstream tasks across four datasets. Trained from scratch, RADIANT achieves higher mean performance than X-ray-only self-supervised baselines on all seven tasks. With DINOv3 initialization, it achieves the highest mean performance on every task, significantly outperforming the best off-the-shelf foundation model on four. With fixed X-ray data, more MRI improves classification, regression, and segmentation performance. Ablations highlight anatomy conditioning and show that global pooling, removal of multiple-instance alignment, and slice-based MRI alternatives degrade performance. These results demonstrate that structurally complementary, unpaired 3D data can improve 2D representations by bridging the dimensional gap before alignment.
\end{abstract}

\begin{keywords}
Self-Supervised Learning, Multimodal Representation Learning, Musculoskeletal Imaging, 2D--3D Alignment
\end{keywords}

\section{Introduction}

%%%%%%%%%%%%
%MIDL 2027 allowed 10 pages, excluding references, acknowledgements, and appendices.
%%%%%%%%%%%%%

X-rays are two-dimensional projections of three-dimensional anatomy. This makes them fast, inexpensive, and widely available, but it also removes depth information and superimposes anatomical structures. These limitations matter in musculoskeletal radiology, which spans diverse anatomical sites and often uses radiographs and MRI for diagnosis. Using complementary MRI information during pretraining to improve X-ray-based diagnosis could reduce reliance on MRI at inference while preserving the low cost and widespread accessibility of radiography. Modern self-supervised learning improves radiographic representations using large image collections \citep{caron2020swav,oquab2023dinov2,simeoni2025dinov3, curtovilalta2026}, but does not explicitly exploit volumetric MRI information. This raises a simple question: \emph{can unpaired 3D MRI teach a better 2D X-ray representation?} However, using MRI presents three challenges. MRI cannot be assumed available at inference; paired X-ray--MRI datasets are scarce; and the modalities differ in both appearance and dimensionality. Naive global alignment risks learning modality-specific characteristics, while pooling an MRI volume into one vector discards depth-dependent information. A successful method must therefore use training-only MRI supervision, correspondence without patient pairs, and a bridge between 3D and 2D representations. We introduce RADIANT, a cross-modal pretraining framework that addresses these challenges in three steps. First, anatomy-conditioned prototype banks use coarse anatomical regions as weak correspondence between the unpaired datasets. Second, a learned projection bridge converts each MRI feature volume into multiple depth-attended 2D representations. Third, a multiple-instance objective aligns each X-ray with compatible MRI projections from the same anatomical family, while prototype centroid alignment encourages consistent population structure across modalities. After pretraining, only the X-ray encoder is retained downstream. We evaluate frozen representations on seven classification, regression, and segmentation tasks across four datasets. Our contributions are threefold: (1) we formulate unpaired 3D MRI as training-only supervision for learning an X-ray encoder that requires neither patient correspondence nor MRI at inference; (2) We introduce a learned multi-projection bridge and anatomy-conditioned alignment strategy for bridging the dimensional gap without synthesizing radiographs; and (3) we demonstrate consistent improvements with controlled experiments quantifying MRI's contribution across seven downstream tasks.

\subsection{Related Work}

Large-scale self-supervised methods such as SwAV, DINOv2, and DINOv3 learn transferable visual representations without manual labels \citep{caron2020swav,oquab2023dinov2,simeoni2025dinov3}. Medical adaptations include MoCo-CXR for chest radiographs \citep{sowrirajan2021moco}, RAD-DINO across radiographic datasets \citep{perezgarcia2025raddino}, and SKELEX on 1.2 million musculoskeletal X-rays \citep{kim2026skelex}. These methods demonstrate the value of domain-specific pretraining but remain unimodal: the X-ray encoder learns only from other radiographs. RADIANT instead investigates whether unpaired volumetric MRI can improve an X-ray representation. Multimodal medical pretraining has mainly considered paired data, compatible dimensions, or task-specific transfer \citep{taleb2021multimodal,dou2020unpaired,rui2025brainmvp,ye2024medcoss}. The closest cross-dimensional methods focus on X-ray and CT. UniMiSS jointly pretrains on unpaired 2D X-rays and 3D CT using a dimension-flexible transformer, with MRI used only for downstream evaluation \citep{xie2022unimiss}. UniMiSS+ introduces paired supervision by generating digitally reconstructed radiographs from CT \citep{xie2024unimissplus}. Using a modality available only during training relates to learning using privileged information \citep{vapnik2009lupi} and cross-modal distillation \citep{gupta2016cross}, which typically require paired data. Without pairs, auxiliary modalities can improve unimodal representations through shared parameters \citep{gupta2026better}, and CDSSL-P3D jointly pretrains on 2D and 3D medical images by converting 2D images into pseudo-3D inputs for a 3D model \citep{cdssl2024}. RADIANT instead targets a 2D encoder and transfers information from patient-unpaired MRI without shared parameters, pseudo-3D inputs, or synthetic radiographs. It uses anatomical families as weak correspondence, learns multiple 3D-to-2D feature projections for alignment, and discards the MRI branch after pretraining.

\section{Methodology}

We consider separate datasets of 2D X-rays and 3D MRI volumes without patient-level correspondence. Both datasets are organized into the same coarse anatomical families, which provide weak correspondence across modalities. RADIANT is trained in two stages: modality-specific warm-up, followed by joint training that activates the 3D-to-2D projection bridge and the cross-modal alignment. Figure~\ref{fig:method} provides an overview of the framework. Source code is available at \url{https://github.com/acurtovilalta/Radiant}.

\begin{figure*}[t]
\floatconts
  {fig:method}%
  {\caption{Framework. Unpaired X-rays and MRI volumes from the same anatomical family undergo modality-specific SwAV warm-up using shared anatomy-conditioned prototype banks. During warm-up, the X-ray branch additionally predicts the acquisition view (omitted from the figure for clarity). Joint training adds MIL alignment between X-ray embeddings and learned MRI projections and prototype-centroid alignment. Only the X-ray encoder is retained downstream.}}
  {\includegraphics[width=\textwidth]{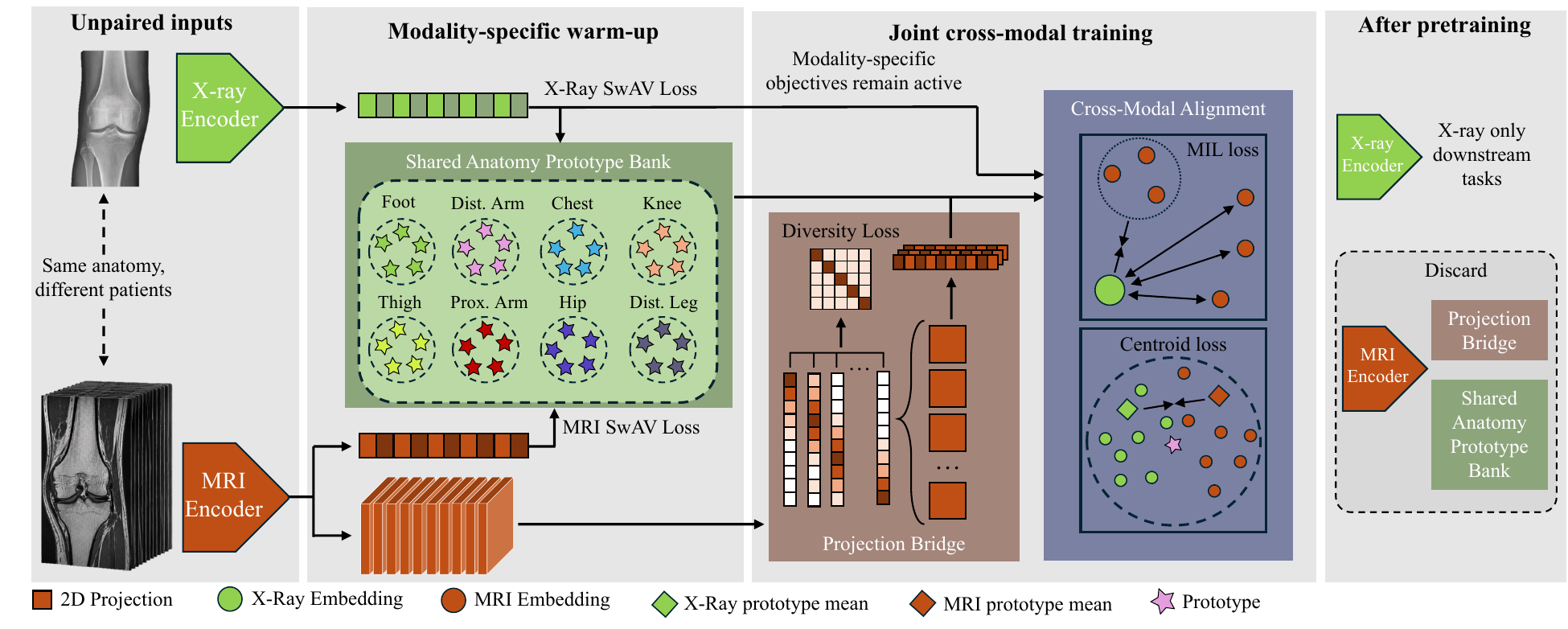}}
\end{figure*}

\subsection{Modality-Specific Warm-Up}
The X-ray encoder is a 2D ResNet-50 or ViT-B/16, initialized as specified for each experiment. The MRI encoder is a 3D ResNet-34 with reduced depth downsampling to preserve depth-resolved feature maps for the projection bridge. It is first pretrained for 50 epochs to reconstruct volumes corrupted with Models Genesis transformations, using a temporary 3D decoder and mean squared error \citep{zhou2021modelsgenesis}; the decoder is then discarded. In each modality, the globally pooled feature is mapped by a two-layer projector to a normalized 256-dimensional embedding and trained with a SwAV objective on two global and two local crops \citep{caron2020swav}. Unlike standard SwAV, the prototype space is partitioned by anatomical family: samples compete only against prototypes of their own family, which are shared between X-rays and MRI. Sinkhorn-Knopp assignments are computed separately per family and modality and predicted across crops. A per-family MRI queue stabilizes assignments when few volumes of a family occur in a batch. The X-ray branch additionally predicts the acquisition view with a linear head trained by cross-entropy ($\mathcal{L}_{\mathrm{view}}$; samples without view metadata are excluded), encouraging sensitivity to projection-dependent geometry.

\subsection{Learned 3D-to-2D Projection Bridge}
Global pooling reduces an MRI feature volume to a single representation and may discard depth-dependent structures relevant to a projected X-ray. We instead learn multiple soft projections from the MRI feature map (Appendix~\ref{app:bridge}). The bridge operates in feature space and does not synthesize radiographs.

Let $V_i \in \mathbb{R}^{C\times D\times H\times W}$ denote the feature map of the final MRI encoder stage, where $C$ is the number of channels, $D$ the feature depth, and $H$, $W$ the in-plane dimensions ($C=256$, $D=16$ for our 32-slice inputs). Each depth position is summarized by spatial averaging, $t_{i,d} = \frac{1}{HW}\sum_{h,w} V_{i,:,d,h,w} \in \mathbb{R}^{C}$. The bridge learns $n$ query vectors $q_1,\dots,q_n \in \mathbb{R}^{C}$, each defining an attention distribution over depth \citep{ilse2018attentionmil, lee2019settransformer}:

%Let

%\begin{equation}
%V_i\in\mathbb{R}^{C\times D\times H\times W}
%\end{equation}

%denote the feature map produced by the final MRI encoder stage, where $C$ is the number of channels, $D$ the feature depth, and $H$, $W$ the in-plane dimensions ($C=512$, $D=16$ for our 32-slice inputs).

%We summarize each depth position by averaging over its spatial dimensions:

%\begin{equation}
%t_{i,d}
%=
%\frac{1}{HW}
%\sum_{h=1}^{H}
%\sum_{w=1}^{W}
%V_{i,:,d,h,w}
%\in\mathbb{R}^{C}.
%\end{equation}

%The bridge learns $n$ query vectors $q_1,\ldots,q_n\in\mathbb{R}^{C}$. Each query defines an attention distribution over depth \citep{ilse2018attentionmil, lee2019settransformer}:

\begin{equation}
\alpha_{i,j,d}
=
\frac{
\exp\!\left(q_j^{\top}t_{i,d}/\tau_p\right)
}{
\sum_{d'=1}^{D}
\exp\!\left(q_j^{\top}t_{i,d'}/\tau_p\right)
},
\end{equation}

where $\tau_p$ is the attention temperature. The resulting 2D feature projection is

\begin{equation}
P_{i,j}
=
\sum_{d=1}^{D}
\alpha_{i,j,d}V_{i,:,d,:,:}
\in\mathbb{R}^{C\times H\times W}.
\end{equation}

This operation removes the depth dimension while preserving the in-plane layout. A shared 2D head ($1\times1$ convolution, batch normalization, ReLU, global average pooling, linear layer) maps each of the $n$ projections to a normalized embedding, representing volume $i$ as a bag $R_i = \{r_{i,1},\dots,r_{i,n}\}$ of 2D-compatible instances. An attention-diversity regularizer discourages redundant depth distributions across queries:
\begin{equation}
\mathcal{L}_{\mathrm{div}}
=
\frac{1}{B_M}
\sum_{i=1}^{B_M}
\frac{2}{n(n-1)}
\sum_{j<k}
\cos^{2}\!\left(\boldsymbol{\alpha}_{i,j},\boldsymbol{\alpha}_{i,k}\right),
\label{eq:div}
\end{equation}
where $\boldsymbol{\alpha}_{i,j}\in\mathbb{R}^{D}$ is the depth attention of query $j$ for volume $i$ and $B_M$ the number of MRI volumes per batch. 
%The bridge is applied to one global MRI crop during joint training.

\subsection{Cross-Modal Alignment}

After warm-up, X-rays and MRI volumes are sampled from the same anatomical families while remaining unpaired at the patient level. We align the modalities using multiple-instance contrastive learning and prototype centroid alignment.

%\paragraph{Multiple-instance contrastive alignment.}
%For X-ray $i$, the positive bag contains all projected embeddings from MRI volumes belonging to the same anatomical family:

%\begin{equation}
%\mathcal{P}_i
%=
%\left\{
%(j,k):a_j^M=a_i^X
%\right\}.
%\end{equation}

%Projections from other anatomical families act as negatives. The similarity between X-ray $i$ and projection $k$ from MRI $j$ is

%\begin{equation}
%s_{i,j,k}
%=
%\frac{
%\left(z_i^X\right)^{\top}r_{j,k}
%}{
%\tau_c
%},
%\end{equation}

%where $\tau_c$ is the contrastive temperature. The multiple-instance loss over a per-GPU batch of $B_X$ X-rays is

%\begin{equation}
%\mathcal{L}_{\mathrm{MIL}}
%=
%-\frac{1}{B_X}
%\sum_{i=1}^{B_X}
%\log
%\frac{
%\sum_{(j,k)\in\mathcal{P}_i}
%\exp(s_{i,j,k})
%}{
%\sum_{j,k}
%\exp(s_{i,j,k})
%}.
%\end{equation}

\paragraph{Multiple-instance contrastive alignment.} For X-ray $i$, the positive bag contains all projected embeddings of MRI volumes from the same anatomical family, $\mathcal{P}_i = \{(j,k) : a_j^{M} = a_i^{X}\}$. Projections from other families act as negatives. With similarity $s_{i,j,k} = (z_i^{X})^{\top} r_{j,k}/\tau_c$ and contrastive temperature $\tau_c$, the loss over a per-GPU batch of $B_X$ X-rays is
\begin{equation}
\mathcal{L}_{\mathrm{MIL}} = -\frac{1}{B_X}\sum_{i=1}^{B_X} \log \frac{\sum_{(j,k)\in\mathcal{P}_i}\exp(s_{i,j,k})}{\sum_{j,k}\exp(s_{i,j,k})}.
\label{eq:mil}
\end{equation}
This formulation does not assume that one MRI projection is the correct match for an X-ray. Instead, it rewards compatibility with any projection from the same anatomical family.

\paragraph{Prototype centroid alignment.}
We additionally align the population structure learned by the two modalities. For each anatomical family $a\in\mathcal{A}$ in the batch and each prototype $p\in\mathcal{V}_a$ occupied in both modalities, we compute assignment-weighted mean X-ray and MRI embeddings and penalize the squared distance between their $\ell_2$-normalized centroids $c_{a,p}^X$ and $c_{a,p}^M$:

\begin{equation}
\mathcal{L}_{\mathrm{cent}}
=
\frac{1}{|\mathcal{A}|}
\sum_{a\in\mathcal{A}}
\frac{1}{|\mathcal{V}_a|}
\sum_{p\in\mathcal{V}_a}
\frac{1}{d}
\left\|
c_{a,p}^X - c_{a,p}^M
\right\|_2^2,
\end{equation}

where $d=256$ is the embedding dimension. The $1/d$ factor corresponds to averaging the squared error over embedding dimensions (mean-reduced MSE). The resulting loss encourages a prototype to represent similar anatomical content in both modalities.

\subsection{Training Objective and Curriculum}
Training has two stages. During \emph{warm-up}, both branches are trained independently with the objectives of Section~2.1: both branches for 20 epochs when the X-ray encoder is trained from scratch, or 4 epochs when it is initialized from pretrained weights. Pretrained X-ray backbones remain frozen during warm-up, so only the projector, prototypes, and view head are trained. They are then unfrozen top-down (one ResNet-50 stage every three epochs, or two ViT-B blocks every two epochs with the patch embedding last) and become fully trainable after approximately 12 joint epochs. During \emph{joint training} (46 epochs for all models), the view head is disabled, anatomy-matched X-ray and MRI batches activate the projection bridge and cross-modal objectives, and both SwAV losses remain active:
\begin{equation}
\mathcal{L} = \mathcal{L}_{\mathrm{SwAV}}^{X} + \mathcal{L}_{\mathrm{SwAV}}^{M} + \lambda_{\mathrm{MIL}}\mathcal{L}_{\mathrm{MIL}} + \lambda_{\mathrm{div}}\mathcal{L}_{\mathrm{div}} + \lambda_{\mathrm{cent}}(t)\,\mathcal{L}_{\mathrm{cent}}.
\end{equation}
The MIL and diversity losses apply at full weight from the start of joint training, whereas $\lambda_{\mathrm{cent}}(t)$ increases linearly from zero to its final value over the first ten joint epochs. The optimizer and learning-rate schedule continue across both stages without resetting. After pretraining, only the X-ray backbone is retained; the MRI branch, projectors, projection bridge, prototype banks, and auxiliary heads are discarded. %Classification and regression tasks use its globally pooled representation.

\section{Experiments and Results}

\subsection{Pretraining Data and Implementation Details}

Pretraining uses 95,428 musculoskeletal X-rays and 43,924 MRI volumes. The X-ray dataset comprises 55,423 internal images collected in TUM University Hospital Musculoskeletal Tumor Center (ethical approval: 2024-342-S-CB) and 40,005 images from MURA \citep{rajpurkar2017mura}; all MRI volumes are internal. Samples from both modalities are assigned to eight shared anatomical families: distal arm, proximal arm, chest, knee, foot, thigh, hip and distal leg; head and spine images are excluded. Families are assigned from study descriptions for internal X-rays, from MURA study categories (e.g., wrist, hand, forearm $\rightarrow$ distal arm), and from series descriptions for MRI. MRI were acquired in coronal and sagittal planes with T1, T2 and STIR sequences. Axial acquisitions were excluded because collapsing their slice axis yields cross-sectional rather than radiograph-like projections. A patient-level 5\% split from each modality is reserved for pretraining validation. Per GPU, X-ray and MRI batches contain 32 and 16 samples from four randomly drawn anatomical families shared by both modalities. Training uses AdamW with cosine learning-rate decay; preprocessing, augmentation, and optimizer settings are detailed in Appendix~\ref{app:implementation}. For each backbone, hyperparameters are selected from 25 40-epoch random-search trials using the lowest X-ray validation loss among configurations with non-collapsed prototype utilization. This procedure selected $n=8$ projection queries: sensitivity to this choice is examined in Appendix~\ref{app:projection_sensitivity}. RADIANT-X, SwAV and DINOv2 baselines are tuned with the same procedure. Each control reuses the hyperparameters of the method it modifies (C1, C3: RADIANT-X; C2, C4: RADIANT); for C3, the MRI loss weight was additionally selected. Ablations reuse the hyperparameters of the full model. Final models are trained using mixed precision and distributed data parallelism on two NVIDIA A100 80GB GPUs and evaluated at their final checkpoint.

\subsection{Downstream Tasks and Evaluation Protocol}

We evaluate the frozen X-ray encoder on seven tasks across four datasets, including two tasks from an internal clinical cohort (no overlapping patients with the pretraining dataset). Classification comprises bone-tumor malignancy prediction (DT1; internal; $n=1{,}784$), binary fracture detection (DT2; FracAtlas; $n=4{,}024$) and three-class fracture count (DT3; no, one, or two fractures; $n=3{,}999$) \citep{fracatlas}, and five-class Kellgren-Lawrence grading (DT4; Osteoarthritis Initiative; $n=8{,}953$) \citep{oai}. DT5 evaluates bone-age regression on the RSNA dataset ($n=12{,}611$) \citep{rsna}. Segmentation comprises internal bone-tumor segmentation (DT6; $n=1{,}896$) and fracture segmentation (DT7; FracAtlas; $n=717$). Radiographs are converted to grayscale, resized to $224\times224$ pixels, and normalized per image. The encoder remains frozen throughout evaluation. Classification and regression use a linear head on the globally pooled representation, trained with cross-entropy and mean squared error, respectively. Class weighting is applied to DT4. Segmentation uses a multi-scale decoder on frozen encoder features (skip connections from ResNet layers 2--3 or ViT block 4), trained with Dice loss. All tasks use patient-level five-fold cross-validation. Classification folds are additionally stratified by class, and validation partitions are used for early stopping and task-specific hyperparameter selection. We report mean and standard deviation across folds using test balanced accuracy for classification, mean absolute error for regression (months), and Dice score for segmentation. All models use identical preprocessing, splits, and downstream training protocols. Statistical significance is assessed with a paired bootstrap over patients (10,000 resamples); because all models share identical folds, each resample compares models on the same patients. We report two-sided $p$-values for the difference in the task metric and correct within each comparison family using the Holm-Bonferroni procedure.

\begin{table*}[htbp]
%\label{tab:main_results}%
\floatconts
{tab:main_results}
  {\caption{Frozen encoder evaluation (mean over five folds). Bold: best among models pretrained from scratch on our data; bold and underlined: best overall. \textcolor{red}{$\downarrow$}: off-the-shelf model worse than the best from-scratch model. $^\dagger$/$^\ddagger$: significantly better than the matched RADIANT-X control / than the best off-the-shelf model. DT1-DT4 (balanced accuracy), DT5 (MAE), DT6-DT7 (Dice). Full results and significance are in Appendix~\ref{app:full_results} and ~\ref{app:significance}.}}%
  
  {
  %\small
  \setlength{\tabcolsep}{1pt}
  \begin{tabular}{llccccccc}
  \toprule
  %&
  %& \bfseries DT1
  %& \bfseries DT2
  %& \bfseries DT3
  %& \bfseries DT4
  %& \bfseries DT5
  %& \bfseries DT6
  %& \bfseries DT7 \\

  \bfseries Model
  & \bfseries Arch.
  & \bfseries DT1
  & \bfseries DT2
  & \bfseries DT3
  & \bfseries DT4
  & \bfseries DT5
  & \bfseries DT6
  & \bfseries DT7 \\

  \hline
  \noalign{\vskip 3pt}
  \multicolumn{9}{l}{\bfseries Pretrained from scratch on our data} \\
  SwAV
  & ResNet-50
  & $63.99$
  & $64.25$
  & $52.75$
  & $29.76$
  & $28.03$
  & $47.45$
  & $25.65$ \\

  DINOv2
  & ViT-B
  & $61.48$
  & $63.05$
  & $44.45$
  & $30.60$
  & $23.94$
  & $31.70$
  & $19.50$ \\

  RADIANT-X
  & ResNet-50
  & $63.59$
  & $62.31$
  & $51.39$
  & $35.19$
  & $24.16$
  & $43.59$
  & $32.27$ \\

    RADIANT-X
  & ViT-B
  & $59.52$
  & $57.87$
  & $41.67$
  & $32.33$
  & $23.76$
  & $34.63$
  & $29.80$ \\

  RADIANT
  & ResNet-50
  & $64.74$
  & $\mathbf{66.60}^\dagger$
  & $\mathbf{53.72}$
  & $\mathbf{39.06}^\dagger$
  & $\mathbf{21.58}^\dagger$
  & $\mathbf{49.21}^\dagger$
  & $\mathbf{34.34}^\dagger$ \\

  RADIANT
  & ViT-B
  & $\mathbf{64.94}^\dagger$
  & $64.10^\dagger$
  & $48.00^\dagger$
  & $34.18$
  & $23.48$
  & $43.91^\dagger$
  & $30.32$ \\

  \hline
  \noalign{\vskip 3pt}
  \multicolumn{9}{l}{\bfseries Off-the-shelf pretrained models} \\
  ImageNet ResNet
  & ResNet-50
  & $66.51$
  & $68.78$
  & $51.52$\,\textcolor{red}{$\downarrow$}
  & $26.99$\,\textcolor{red}{$\downarrow$}
  & $21.69$\,\textcolor{red}{$\downarrow$}
  & $48.32$\,\textcolor{red}{$\downarrow$}
  & $33.81$\,\textcolor{red}{$\downarrow$} \\

  RadImageNet
  & ResNet-50
  & $58.63$\,\textcolor{red}{$\downarrow$}
  & $63.58$\,\textcolor{red}{$\downarrow$}
  & $46.82$\,\textcolor{red}{$\downarrow$}
  & $32.63$\,\textcolor{red}{$\downarrow$}
  & $24.29$\,\textcolor{red}{$\downarrow$}
  & $32.73$\,\textcolor{red}{$\downarrow$}
  & $25.35$\,\textcolor{red}{$\downarrow$} \\

  TorchXRayVision
  & ResNet-50
  & $62.04$\,\textcolor{red}{$\downarrow$}
  & $58.82$\,\textcolor{red}{$\downarrow$}
  & $41.57$\,\textcolor{red}{$\downarrow$}
  & $33.41$\,\textcolor{red}{$\downarrow$}
  & $26.37$\,\textcolor{red}{$\downarrow$}
  & $35.79$\,\textcolor{red}{$\downarrow$}
  & $19.99$\,\textcolor{red}{$\downarrow$} \\

  DINOv2
  & ViT-B
  & $74.12$
  & $74.29$
  & $57.04$
  & $36.95$\,\textcolor{red}{$\downarrow$}
  & $13.75$
  & $62.58$
  & $50.00$ \\

  DINOv3
  & ViT-B
  & $74.59$
  & $74.01$
  & $58.01$
  & $36.71$\,\textcolor{red}{$\downarrow$}
  & $13.44$
  & $61.58$
  & $49.30$ \\

  RAD-DINO
  & ViT-B
  & $68.89$
  & $68.99$
  & $52.07$\,\textcolor{red}{$\downarrow$}
  & $33.58$\,\textcolor{red}{$\downarrow$}
  & $24.32$\,\textcolor{red}{$\downarrow$}
  & $58.60$
  & $45.20$ \\

  SKELEX
  & ViT-L
  & $70.16$
  & $73.64$
  & $52.95$\,\textcolor{red}{$\downarrow$}
  & $40.76$
  & $14.14$
  & $62.78$
  & $48.44$ \\

  Adam-v2
  & ConvNeXt
  & $68.52$
  & $63.72$\,\textcolor{red}{$\downarrow$}
  & $46.23$\,\textcolor{red}{$\downarrow$}
  & $29.71$\,\textcolor{red}{$\downarrow$}
  & $21.77$\,\textcolor{red}{$\downarrow$}
  & $42.29$\,\textcolor{red}{$\downarrow$}
  & $19.26$\,\textcolor{red}{$\downarrow$} \\

  \hline
  \noalign{\vskip 3pt}
  \multicolumn{9}{l}{\bfseries RADIANT with pretrained initialization} \\

RADIANT-X (ImageNet)
  & ResNet-50
  & $ 62.72$
  & $ 71.19$
  & $ 52.71$
  & $ 36.59$
  & $ 18.84$
  & $ 54.36$
  & $ 41.53$ \\

  RADIANT-X (DINOv3)
  & ViT-B
  & $73.31$
  & $69.45$
  & $54.31$
  & $38.98$
  & $12.89$
  & $61.60$
  & $47.68$ \\

  RADIANT (ImageNet)
  & ResNet-50
  & $66.93^\dagger$
  & $71.10$
  & $56.02^\dagger$
  & $47.42^\dagger$
  & $13.16^\dagger$
  & $60.10^\dagger$
  & $47.20^\dagger$ \\

  RADIANT (DINOv3)
  & ViT-B
  & \underline{$\mathbf{76.25}^\dagger$}
  & \underline{$\mathbf{76.83}^{\dagger\ddagger}$}
  & \underline{$\mathbf{58.11}$}
  & \underline{$\mathbf{49.53}^{\dagger\ddagger}$}
  & \underline{$\mathbf{12.64}^{\dagger\ddagger}$}
  & \underline{$\mathbf{63.52}^\dagger$}
  & \underline{$\mathbf{52.50}^{\dagger\ddagger}$} \\

  \bottomrule
  \end{tabular}%
  }
  %}
\end{table*}

\subsection{Comparison with Self-Supervised and Foundation Models}

Table~\ref{tab:main_results} compares RADIANT with X-ray-only self-supervised methods trained on the same X-ray data and with off-the-shelf pretrained models. Off-the-shelf baselines comprise an ImageNet-pretrained ResNet-50 \citep{deng2009imagenet,he2016resnet}, RadImageNet \citep{mei2022radimagenet}, TorchXRayVision (trained at 512×512, evaluated at 224×224) \citep{cohen2022torchxrayvision}, DINOv2 \citep{oquab2023dinov2}, DINOv3 \citep{simeoni2025dinov3}, RAD-DINO \citep{perezgarcia2025raddino}, SKELEX \citep{kim2026skelex}, and Adam-v2 \citep{taher2024adamv2}. All encoders are frozen, and only the downstream heads described above are trained. We additionally include RADIANT-X: an X-ray-only control containing the anatomy-conditioned SwAV objective and view-prediction loss. It uses the same X-ray data, augmentations, optimizer, training duration, backbone, initialization, and hyperparameter-tuning as full RADIANT, but excludes the MRI encoder and all cross-modal components. RADIANT-X does not consistently outperform the corresponding X-ray-only SSL baseline, indicating that the X-ray-side modifications alone do not explain the final performance. Full RADIANT achieves higher mean performance than RADIANT-X and the corresponding SwAV or DINOv2 baseline on all seven tasks, with significant improvements over RADIANT-X on 5/7 tasks for ResNet-50 and 4/7 for ViT-B when trained from scratch. RADIANT also complements large-scale prior pretraining. With ImageNet and DINOv3 initialization, it significantly outperforms the matched RADIANT-X control on 6/7 tasks for both backbones. When initialized with DINOv3, it achieves the highest mean performance among the evaluated models on all seven tasks, significantly outperforming the best off-the-shelf model on 4/7 tasks. These results show that the proposed MRI supervision remains useful when applied to an already strong X-ray representation.

\subsection{Ablation and Control Studies}
We ablate RADIANT's components using ResNet-50 trained from scratch and add controls for alternative explanations (Table~\ref{tab:ablations_final}).

\paragraph{Ablations.} Replacing the projection bridge with global pooling (A1), removing MIL (A3), and removing centroid alignment (A4) consistently degrade performance across all seven tasks. Among the ablations, removing anatomy conditioning (A5) causes the largest loss on five tasks; diversity regularization (A2) helps six tasks but slightly worsens DT5.

\paragraph{Controls.} C1 (X-ray-only anatomy MIL) adds Eq.~\ref{eq:mil} to RADIANT-X, replacing MRI projections with same-family X-ray embeddings; it tests whether extra family-level supervision suffices. C2 (shuffled MRI anatomy) randomizes MRI family assignments throughout all anatomy-conditioned components while preserving the data, objectives, and schedule. C3 (SliceSwAV) trains a single 2D ResNet-50 with SwAV on X-rays and MRI slices without cross-modal alignment; the MRI loss weight ($\lambda_{\text{MRI}}=0.25$) was selected with the same pretraining-validation criterion. C4 (SliceRADIANT) replaces the 3D MRI encoder with a 2D encoder processing eight slices per MRI volume. C1 remains below RADIANT on all tasks (significantly on four) and does not consistently beat RADIANT-X, indicating that additional anatomy supervision alone does not explain the gains. C2 recovers 29\%, 60\%, 89\%, and 98\% of RADIANT's gain over RADIANT-X on DT2, DT5, DT6, and DT7, respectively, but falls below RADIANT-X on DT1 and DT3. It is significantly worse than RADIANT on all classification and regression tasks, but not on segmentation. Thus, unpaired MRI provides some benefit even without correct anatomical matches, whereas the classification and regression gains depend on correct correspondence. C3 underperforms RADIANT on all seven tasks and falls below X-ray-only SwAV, likely because MRI gradients interfere with X-ray learning when both modalities share one backbone and prototype bank. C4, which isolates the projection bridge, underperforms RADIANT on all seven tasks, significantly on four, supporting volumetric MRI modeling over slice-based alternatives for classification and regression. Together, the ablations and controls support preserving depth-dependent MRI information before alignment, using anatomy as weak correspondence, and combining instance- and population-level alignment.

\begin{table}[t]
%\label{tab:ablations_final}%
\floatconts
{tab:ablations_final}
{\caption{Ablation and control results across seven downstream
tasks (mean over five folds). Bold indicates the best result. DT1-DT4 (balanced accuracy), DT5 (MAE), DT6-DT7 (Dice). For controls, $^\dagger$ indicates significantly worse performance than RADIANT (Holm-corrected). Full results are in Appendix~\ref{app:full_ablations} and ~\ref{app:significance_controls}.}}%
{%
\setlength{\tabcolsep}{2pt}
\begin{tabular}{@{}lccccccc@{}}
\toprule
\bfseries Configuration
& \bfseries DT1
& \bfseries DT2
& \bfseries DT3
& \bfseries DT4
& \bfseries DT5
& \bfseries DT6
& \bfseries DT7 \\
\midrule

\bfseries RADIANT
& $\mathbf{64.74}$
& $\mathbf{66.60}$
& $\mathbf{53.72}$
& $\mathbf{39.06}$
& $21.58$
& $\mathbf{49.21}$
& $\mathbf{34.34}$ \\

\midrule
A1: Global pooling
& $61.55$
& $63.08$
& $49.09$
& $35.24$
& $24.26$
& $48.19$
& $33.13$ \\

A2: No diversity
& $62.58$
& $64.11$
& $51.49$
& $37.56$
& $\mathbf{20.86}$
& $48.79$
& $34.04$ \\

A3: No MIL
& $62.62$
& $61.28$
& $43.52$
& $35.33$
& $23.30$
& $44.67$
& $31.35$ \\

A4: No centroid
& $62.74$
& $61.33$
& $45.85$
& $32.99$
& $23.60$
& $43.24$
& $31.58$ \\

A5: No anatomy
& $61.99$
& $58.55$
& $47.22$
& $30.05$
& $25.56$
& $36.98$
& $29.35$ \\

\midrule
C1: X-ray MIL
& $62.88$
& $61.17^\dagger$
& $47.55^\dagger$
& $37.79$
& $23.85^\dagger$
& $42.57^\dagger$
& $33.61$ \\

C2: Shuffled anatomy
& $61.10^\dagger$
& $63.54^\dagger$
& $49.34^\dagger$
& $36.21^\dagger$
& $22.60^\dagger$
& $48.60$
& $34.30$ \\

C3: SliceSwAV
& $59.35^\dagger$
& $54.50^\dagger$
& $39.92^\dagger$
& $24.03^\dagger$
& $29.18^\dagger$
& $32.51^\dagger$
& $24.50^\dagger$ \\

C4: SliceRADIANT
& $61.18^\dagger$
& $63.91^\dagger$
& $51.40$
& $35.94^\dagger$
& $22.34^\dagger$
& $48.71$
& $34.31$ \\

\bottomrule
\end{tabular}%
}
%}
\end{table}

\begin{figure*}[t]
\floatconts
  {fig:mri_contribution}%
  {\caption{Contribution of unpaired MRI. Mean $\pm$ standard deviation across five folds.}}%
  {\centering
   \includegraphics[width=0.95\textwidth]{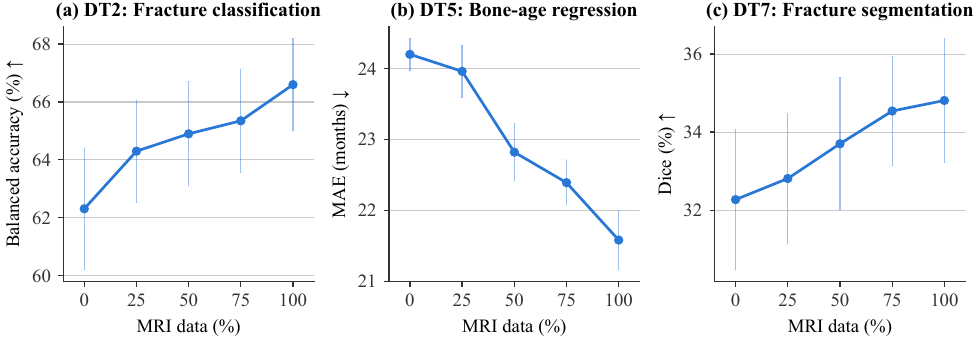}}
\end{figure*}

\paragraph{MRI scaling and depth attention.} With fixed X-ray data and MRI fractions applied to both reconstruction pretraining and joint training, performance improves consistently as MRI availability increases (Figure~\ref{fig:mri_contribution}). Because all other settings remain fixed, this experiment isolates the contribution of unpaired MRI supervision. Besides, the learned depth attention of the projection bridge is selective (mean normalized entropy $\bar{H}=0.35$) and complementary across queries (mean normalized pairwise Jensen--Shannon divergence $0.83$), with queries attending to distinct depth ranges (Appendix~\ref{app:attention_analysis}). Appendix~\ref{app:additional_results} reports scaling and end-to-end fine-tuning experiments.

\section{Discussion and Conclusions}

This study demonstrates that unpaired 3D MRI can improve X-ray representations without requiring MRI at inference. The improvements observed even with large-scale pretrained encoders suggest that complementary modalities can enrich representations beyond unimodal pretraining. Importantly, our findings indicate that patient-level correspondence is not a prerequisite for effective cross-dimensional transfer, provided that weak anatomical correspondence and suitable feature representations are established. The greater sensitivity of classification and regression to anatomical correspondence and volumetric modeling suggests that different downstream tasks may benefit from different forms of cross-modal supervision. More broadly, these findings support a pretraining paradigm in which richer imaging modalities enhance representations of more accessible ones. From a clinical perspective, using complementary MRI information exclusively during pretraining offers a promising direction toward improving musculoskeletal diagnosis from X-rays alone, particularly given the low cost and accessibility of radiography. However, several limitations remain. RADIANT relies on anatomical labels to establish weak correspondence, although these are easier to obtain than patient-level pairs. The MRI data come from a single institutional collection, and evaluation focuses on musculoskeletal imaging; generalization to other domains remains untested. Moreover, the unpaired setting prevents direct identification of the patient-specific structures contributing to transfer. All models were pretrained with a single seed; the bootstrap captures downstream sampling variability but not variance across pretraining runs. Future work should investigate multi-institutional datasets, other complementary 3D modalities, and small paired subsets to assess the anatomical meaning of the learned projections. In conclusion, RADIANT demonstrates that structurally complementary, patient-unpaired 3D data can improve 2D target-modality representations. By bridging the dimensional gap before anatomy-conditioned alignment, it provides a practical framework for using volumetric information without requiring paired data or additional modalities at inference.

\clearpage  % Acknowledgements, references, and appendix do not count toward the page limit (if any)
% Acknowledgments---Will not appear in anonymized version
\midlacknowledgments{
Supported by the Nemetschek Innovation Foundation, the Bavarian State Ministry of Science and the Arts (KIDS), and BMFTR under the DataXperiment (OSSIUM). 

%The authors have no relevant financial or non-financial interests to disclose. ChatGPT and Grammarly were used for grammar and Claude for coding support. All AI-assisted output was reviewed and revised by the authors.
}

\bibliography{midl-samplebibliography}

\appendix
\raggedbottom
\section{Projection Bridge and Learnable Queries}
\subsection{Overview}
\label{app:bridge}
\begin{figure}[H]
\floatconts
  {fig:projection_bridge}%
  {\caption{Detailed projection bridge. The projection bridge uses learned queries to attend over feature depth, producing $n$ weighted 2D feature projections that a shared head maps to normalized embeddings.}}
  {\includegraphics[width=\textwidth]{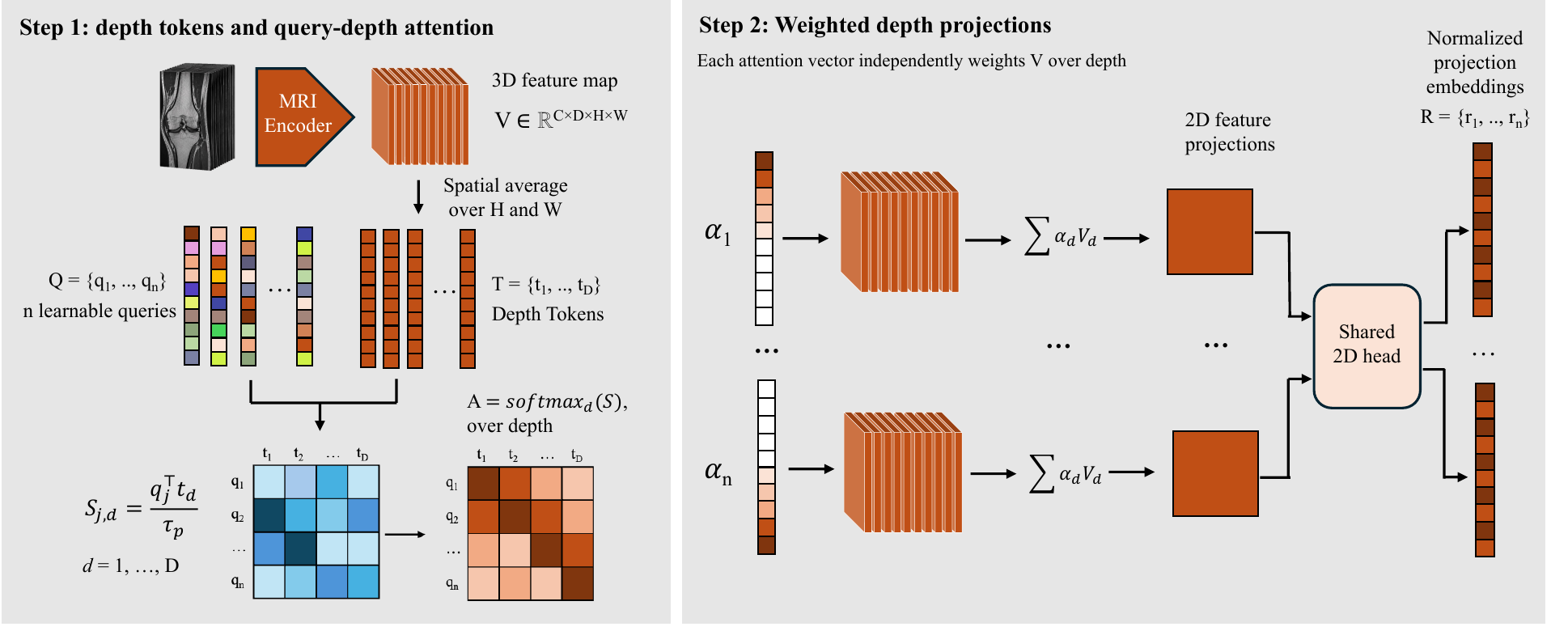}}
\end{figure}

\subsection{Attention Analysis}
\label{app:attention_analysis}
We examine the learned depth-attention distributions on 2,196 held-out MRI volumes. Each crop of 32 slices is reduced by the MRI encoder to $D=16$ depth tokens, attended by $n=8$ learnable queries. Figure~\ref{fig:attention_analysis}(a) shows the mean attention weights across volumes, with queries ordered by their mean attended depth. The diagonal pattern indicates specialization: outermost queries (q1 and q8) concentrate near volume boundaries, while intermediate queries attend to different depth regions. Figure~\ref{fig:attention_analysis}(b) shows the mean attention $\pm$ SD across volumes, with most queries peaking above the uniform baseline $1/D$. Attention selectivity is quantified by normalized entropy, $H(\alpha)/\log D$. Normalized pairwise Jensen--Shannon (JS) divergence measures query complementarity. Figure~\ref{fig:attention_analysis}(c) shows three representative volumes selected by proximity to their anatomical family's mean attention profile. Each row compares the center slice with input-space intensity projections weighted by shallow (q1), intermediate (q5), and deep (q8) queries. Here, $\bar{z}$ denotes the attention-weighted mean normalized depth. These visualizations illustrate the regions emphasized by each query; the actual bridge operates on MRI feature maps.

\begin{figure}[H]
\floatconts
  {fig:attention_analysis}%
  {\caption{(a) Mean attention weights across depth. (b) Mean $\pm$ SD across volumes, with uniform baseline $1/D$. (c) Representative attention-weighted MRI intensity projections.
}}
    {\includegraphics[width=0.80\textwidth]{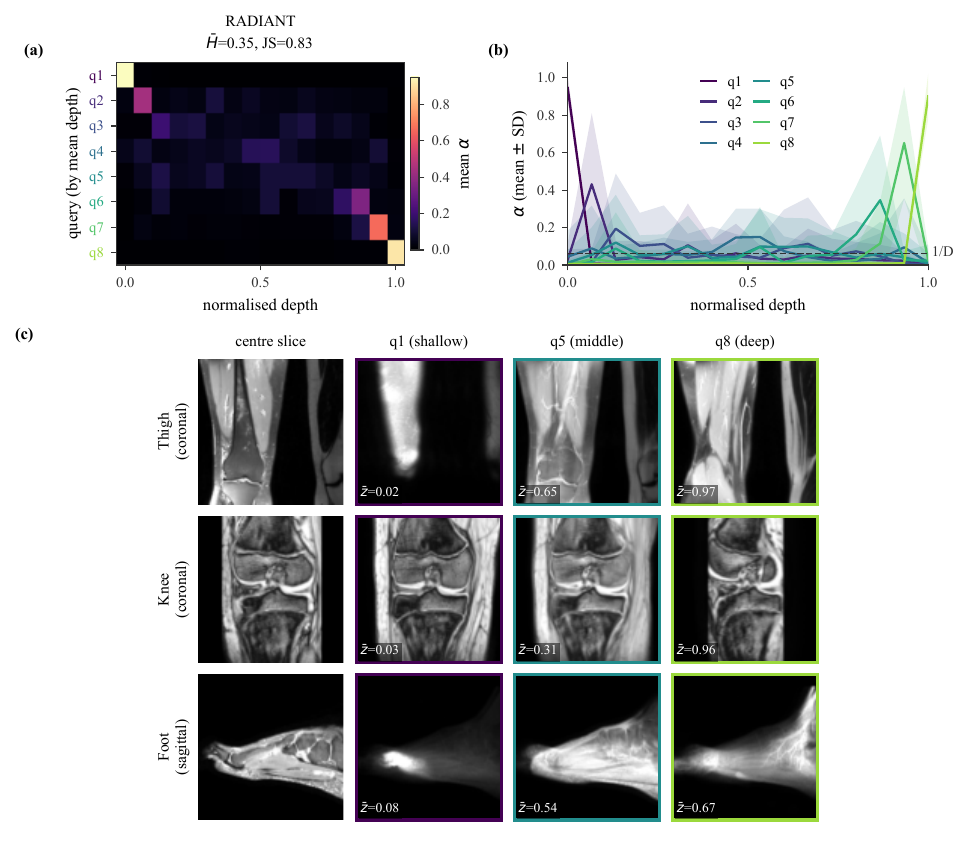}}
  %{\includegraphics[width=\textwidth]{figures/depth_attention_final.pdf}}
\end{figure}

\section{Implementation Details}
\label{app:implementation}

\paragraph{Preprocessing and augmentation.}
Images are loaded from preprocessed NIfTI files and normalized independently. X-rays use two $224\times224$ global crops and two $96\times96$ local crops. MRI uses two global and two local views of the same sampled 32-slice volume, resized to $32\times192\times192$ and $32\times128\times128$ voxels, respectively. Using the same volume preserves depth correspondence across MRI views. Augmentations include random resized cropping, small affine transformations, intensity perturbations, Gaussian blur, and noise. Flips are disabled to preserve anatomical laterality. All projected embeddings have 256 dimensions, and each anatomical family has 96 prototypes.

\paragraph{Optimization.}
The learning rates are $4.48\times10^{-4}$ for ResNet-50 and $1.35\times10^{-4}$ for ViT-B/16, with respective weight decays of $4.07\times10^{-6}$ and $4.26\times10^{-6}$. Table~\ref{tab:hyperparams} lists the loss weights, temperatures, and training length of the final RADIANT models. Learning rate, weight decay, learning-rate warm-up, minimum learning-rate ratio, gradient-clipping norm, and the loss weights were selected by random search (25 trials of 40 epochs) using the pretraining-validation criterion of Section~3.1.

\begin{table}[H]
\centering
\caption{Loss weights, temperatures, and training length of the final RADIANT
models.}
\label{tab:hyperparams}
  \setlength{\tabcolsep}{2pt}
\begin{tabular}{lcccc}
\toprule
Hyperparameter & scratch ResNet-50 & scratch ViT-B & ResNet-50 init. & ViT-B init. \\
\midrule
$\lambda_{\mathrm{MIL}}$            & 0.037 & 0.034 & 0.037 & 0.036\\
$\lambda_{\mathrm{div}}$            & 0.042 & 0.032 & 0.040 & 0.039 \\
$\lambda_{\mathrm{cent}}$ (final)   & 3.87  & 1.65  & 2.64 & 1.90 \\
$\tau_c$ (contrastive)              & 0.07  & 0.07  & 0.07 & 0.07 \\
$\tau_p$ (depth attention)          & 0.5   & 0.5   & 0.5 & 0.5 \\
X-ray and MRI warm-up epochs                & 20    & 20    & 4 & 4  \\
Joint training epochs               & 46    & 46    & 46 & 46  \\
\bottomrule
\end{tabular}
\end{table}

%\section{Implementation Details}
%\label{app:implementation}

%Table~\ref{tab:hyperparams} lists the loss weights, temperatures, and training length of the final RADIANT models. Learning rate, weight decay, learning-rate warm-up, minimum learning-rate ratio, gradient-clipping norm, and the loss weights were selected by random search (25 trials of 40 epochs) using the pretraining-validation criterion of Section~3.1.

\section{Full Results}
\subsection{Full Frozen-Encoder Results}
\label{app:full_results}

\setlength{\arrayrulewidth}{1.2pt}

% ============================================================
% PART A: CLASSIFICATION TASKS (DT1-DT4)
% ============================================================

\begin{table}[H]
\floatconts
{tab:main_results_full_classification}
{\caption{Frozen encoder evaluation: classification tasks
(DT1--DT4, balanced accuracy; mean $\pm$ SD over five folds).
Bold: best among models pretrained from scratch on our data;
bold and underlined: best overall.
\textcolor{red}{$\downarrow$}: off-the-shelf model worse than
the best from-scratch model.
$^\dagger$/$^\ddagger$: significantly better than the matched
RADIANT-X control / the best off-the-shelf model;
Appendix~\ref{app:significance}.}}%
{%
\setlength{\tabcolsep}{3pt}
\begin{tabular}{@{}llcccc@{}}
\toprule
&
& \bfseries DT1
& \bfseries DT2
& \bfseries DT3
& \bfseries DT4 \\

\bfseries Model
& \bfseries Architecture
& \bfseries Bal Acc
& \bfseries Bal Acc
& \bfseries Bal Acc
& \bfseries Bal Acc \\

\midrule
\multicolumn{6}{l}{\bfseries Pretrained from scratch on our data} \\

SwAV
& ResNet-50
& $63.99 \pm 2.12$
& $64.25 \pm 1.89$
& $52.75 \pm 2.19$
& $29.76 \pm 1.10$ \\

DINOv2
& ViT-B
& $61.48 \pm 1.86$
& $63.05 \pm 1.93$
& $44.45 \pm 1.20$
& $30.60 \pm 0.87$ \\

RADIANT-X
& ResNet-50
& $63.59 \pm 2.53$
& $62.31 \pm 2.11$
& $51.39 \pm 5.20$
& $35.19 \pm 1.89$ \\

RADIANT-X
& ViT-B
& $59.52 \pm 2.73$
& $57.87 \pm 0.30$
& $41.67 \pm 3.49$
& $32.33 \pm 2.05$ \\

RADIANT
& ResNet-50
& $64.74 \pm 2.40$
& $\mathbf{66.60 \pm 1.61}^\dagger$
& $\mathbf{53.72 \pm 3.88}$
& $\mathbf{39.06 \pm 1.99}^\dagger$ \\

RADIANT
& ViT-B
& $\mathbf{64.94 \pm 2.52}^\dagger$
& $64.10 \pm 2.10^\dagger$
& $48.00 \pm 1.41^\dagger$
& $34.18 \pm 0.80$ \\

\midrule
\multicolumn{6}{l}{\bfseries Off-the-shelf pretrained models} \\

ImageNet ResNet
& ResNet-50
& $66.51 \pm 1.51$
& $68.78 \pm 2.79$
& $51.52 \pm 3.67$\,\textcolor{red}{$\downarrow$}
& $26.99 \pm 0.30$\,\textcolor{red}{$\downarrow$} \\

RadImageNet
& ResNet-50
& $58.63 \pm 1.25$\,\textcolor{red}{$\downarrow$}
& $63.58 \pm 1.81$\,\textcolor{red}{$\downarrow$}
& $46.82 \pm 1.94$\,\textcolor{red}{$\downarrow$}
& $32.63 \pm 2.38$\,\textcolor{red}{$\downarrow$} \\

TorchXRayVision
& ResNet-50
& $62.04 \pm 1.24$\,\textcolor{red}{$\downarrow$}
& $58.82 \pm 1.77$\,\textcolor{red}{$\downarrow$}
& $41.57 \pm 2.34$\,\textcolor{red}{$\downarrow$}
& $33.41 \pm 0.77$\,\textcolor{red}{$\downarrow$} \\

DINOv2
& ViT-B
& $74.12 \pm 1.37$
& $74.29 \pm 2.13$
& $57.04 \pm 1.50$
& $36.95 \pm 0.91$\,\textcolor{red}{$\downarrow$} \\

DINOv3
& ViT-B
& $74.59 \pm 1.94$
& $74.01 \pm 1.79$
& $58.01 \pm 2.75$
& $36.71 \pm 0.40$\,\textcolor{red}{$\downarrow$} \\

RAD-DINO
& ViT-B
& $68.89 \pm 1.81$
& $68.99 \pm 1.98$
& $52.07 \pm 4.55$\,\textcolor{red}{$\downarrow$}
& $33.58 \pm 1.67$\,\textcolor{red}{$\downarrow$} \\

SKELEX
& ViT-L
& $70.16 \pm 2.32$
& $73.64 \pm 2.07$
& $52.95 \pm 2.82$\,\textcolor{red}{$\downarrow$}
& $40.76 \pm 1.74$ \\

Adam-v2
& ConvNeXt
& $68.52 \pm 3.00$
& $63.72 \pm 2.50$\,\textcolor{red}{$\downarrow$}
& $46.23 \pm 2.20$\,\textcolor{red}{$\downarrow$}
& $29.71 \pm 1.00$\,\textcolor{red}{$\downarrow$} \\

\midrule
\multicolumn{6}{l}{\bfseries RADIANT with pretrained initialization} \\

RADIANT-X
& ResNet-50
& $62.72 \pm 2.56$
& $71.19 \pm 2.16$
& $52.71 \pm 3.77$
& $36.59 \pm 0.59$ \\

RADIANT-X
& ViT-B
& $73.31 \pm 1.37$
& $69.45 \pm 3.71$
& $54.31 \pm 1.93$
& $38.98 \pm 1.31$ \\

RADIANT
& ResNet-50
& $66.93 \pm 2.96^\dagger$
& $71.10 \pm 1.87$
& $56.02 \pm 3.22^\dagger$
& $47.42 \pm 0.94^\dagger$ \\

RADIANT
& ViT-B
& \underline{$\mathbf{76.25 \pm 1.68}^\dagger$}
& \underline{$\mathbf{76.83 \pm 2.73}^{\dagger\ddagger}$}
& \underline{$\mathbf{58.11 \pm 2.33}$}
& \underline{$\mathbf{49.53 \pm 0.96}^{\dagger\ddagger}$} \\

\bottomrule
\end{tabular}%
}
\end{table}

% ============================================================
% PART B: REGRESSION AND SEGMENTATION TASKS (DT5-DT7)
% ============================================================

\begin{table}[H]
\floatconts
{tab:main_results_full_regseg}
{\caption{Frozen encoder evaluation: regression and segmentation
tasks (DT5: MAE; DT6--DT7: Dice; mean $\pm$ SD over five folds).
Bold: best among models pretrained from scratch on our data;
bold and underlined: best overall.
\textcolor{red}{$\downarrow$}: off-the-shelf model worse than
the best from-scratch model.
$^\dagger$/$^\ddagger$: significantly better than the matched
RADIANT-X control / the best off-the-shelf model;
Appendix~\ref{app:significance}.}}%
{%
\setlength{\tabcolsep}{3pt}
\begin{tabular}{@{}llccc@{}}
\toprule
&
& \bfseries DT5
& \bfseries DT6
& \bfseries DT7 \\

\bfseries Model
& \bfseries Architecture
& \bfseries MAE
& \bfseries Dice
& \bfseries Dice \\

\midrule
\multicolumn{5}{l}{\bfseries Pretrained from scratch on our data} \\

SwAV
& ResNet-50
& $28.03 \pm 0.10$
& $47.45 \pm 2.28$
& $25.65 \pm 2.62$ \\

DINOv2
& ViT-B
& $23.94 \pm 0.32$
& $31.70 \pm 2.07$
& $19.50 \pm 1.48$ \\

RADIANT-X
& ResNet-50
& $24.16 \pm 0.23$
& $43.59 \pm 0.92$
& $32.27 \pm 2.80$ \\

RADIANT-X
& ViT-B
& $23.76 \pm 0.42$
& $34.63 \pm 0.92$
& $29.80 \pm 2.83$ \\

RADIANT
& ResNet-50
& $\mathbf{21.58 \pm 0.42}^\dagger$
& $\mathbf{49.21 \pm 1.67}^\dagger$
& $\mathbf{34.34 \pm 2.60}^\dagger$ \\

RADIANT
& ViT-B
& $23.48 \pm 0.31$
& $43.91 \pm 1.07^\dagger$
& $30.32 \pm 2.54$ \\

\midrule
\multicolumn{5}{l}{\bfseries Off-the-shelf pretrained models} \\

ImageNet ResNet
& ResNet-50
& $21.69 \pm 0.14$\,\textcolor{red}{$\downarrow$}
& $48.32 \pm 0.81$\,\textcolor{red}{$\downarrow$}
& $33.81 \pm 2.06$\,\textcolor{red}{$\downarrow$} \\

RadImageNet
& ResNet-50
& $24.29 \pm 0.20$\,\textcolor{red}{$\downarrow$}
& $32.73 \pm 2.17$\,\textcolor{red}{$\downarrow$}
& $25.35 \pm 2.92$\,\textcolor{red}{$\downarrow$} \\

TorchXRayVision
& ResNet-50
& $26.37 \pm 0.23$\,\textcolor{red}{$\downarrow$}
& $35.79 \pm 0.66$\,\textcolor{red}{$\downarrow$}
& $19.99 \pm 1.64$\,\textcolor{red}{$\downarrow$} \\

DINOv2
& ViT-B
& $13.75 \pm 0.17$
& $62.58 \pm 1.02$
& $50.00 \pm 1.02$ \\

DINOv3
& ViT-B
& $13.44 \pm 0.18$
& $61.58 \pm 1.02$
& $49.30 \pm 1.01$ \\

RAD-DINO
& ViT-B
& $24.32 \pm 0.19$\,\textcolor{red}{$\downarrow$}
& $58.60 \pm 1.18$
& $45.20 \pm 1.98$ \\

SKELEX
& ViT-L
& $14.14 \pm 0.18$
& $62.78 \pm 1.18$
& $48.44 \pm 2.13$ \\

Adam-v2
& ConvNeXt
& $21.77 \pm 0.29$\,\textcolor{red}{$\downarrow$}
& $42.29 \pm 0.18$\,\textcolor{red}{$\downarrow$}
& $19.26 \pm 1.95$\,\textcolor{red}{$\downarrow$} \\

\midrule
\multicolumn{5}{l}{\bfseries RADIANT with pretrained initialization} \\

RADIANT-X
& ResNet-50
& $18.84 \pm 0.30$
& $54.36 \pm 1.67$
& $41.53 \pm 3.18$ \\

RADIANT-X
& ViT-B
& $12.89 \pm 0.31$
& $61.60 \pm 0.58$
& $47.68 \pm 2.33$ \\

RADIANT
& ResNet-50
& $13.16 \pm 0.17^\dagger$
& $60.10 \pm 1.89^\dagger$
& $47.20 \pm 3.13^\dagger$ \\

RADIANT
& ViT-B
& \underline{$\mathbf{12.64 \pm 0.10}^{\dagger\ddagger}$}
& \underline{$\mathbf{63.52 \pm 1.78}^\dagger$}
& \underline{$\mathbf{52.50 \pm 2.56}^{\dagger\ddagger}$} \\

\bottomrule
\end{tabular}%
}
\end{table}

\subsection{Full Ablation Results}
\label{app:full_ablations}

% ============================================================
% PART A: CLASSIFICATION TASKS (DT1-DT4)
% ============================================================

\begin{table}[H]
\floatconts
{tab:ablations_full_classification}%
{\caption{Ablation and control results
(DT1--DT4, balanced accuracy; mean $\pm$ SD over five folds).
Bold indicates the best result. For controls, $^\dagger$
indicates significantly worse performance than RADIANT
(Holm-corrected $p<0.05$).}}%
{%
\setlength{\tabcolsep}{3pt}
\renewcommand{\arraystretch}{1.15}
\begin{tabular}{@{}lcccc@{}}
\toprule
\bfseries Configuration
& \bfseries DT1
& \bfseries DT2
& \bfseries DT3
& \bfseries DT4 \\
\midrule

\bfseries RADIANT
& $\mathbf{64.74 \pm 2.40}$
& $\mathbf{66.60 \pm 1.61}$
& $\mathbf{53.72 \pm 3.88}$
& $\mathbf{39.06 \pm 1.99}$ \\

\midrule
A1: Global pooling
& $61.55 \pm 2.76$
& $63.08 \pm 2.00$
& $49.09 \pm 3.38$
& $35.24 \pm 0.94$ \\

A2: No diversity
& $62.58 \pm 2.60$
& $64.11 \pm 1.69$
& $51.49 \pm 6.22$
& $37.56 \pm 1.65$ \\

A3: No MIL
& $62.62 \pm 3.05$
& $61.28 \pm 1.58$
& $43.52 \pm 5.66$
& $35.33 \pm 2.20$ \\

A4: No centroid
& $62.74 \pm 1.32$
& $61.33 \pm 2.39$
& $45.85 \pm 2.05$
& $32.99 \pm 1.47$ \\

A5: No anatomy
& $61.99 \pm 4.07$
& $58.55 \pm 1.76$
& $47.22 \pm 4.06$
& $30.05 \pm 1.61$ \\

\midrule
C1: X-ray MIL
& $62.88 \pm 2.84$
& $61.17 \pm 1.28^\dagger$
& $47.55 \pm 7.05^\dagger$
& $37.79 \pm 1.64$ \\

C2: Shuffled anatomy
& $61.10 \pm 2.12^\dagger$
& $63.54 \pm 2.64^\dagger$
& $49.34 \pm 1.89^\dagger$
& $36.21 \pm 1.56^\dagger$ \\

C3: SliceSwAV
& $59.35 \pm 2.64^\dagger$
& $54.50 \pm 3.22^\dagger$
& $39.92 \pm 5.40^\dagger$
& $24.03 \pm 1.36^\dagger$ \\

C4: SliceRADIANT
& $61.18 \pm 3.21^\dagger$
& $63.91 \pm 2.83^\dagger$
& $51.40 \pm 2.20$
& $35.94 \pm 1.45^\dagger$ \\

\bottomrule
\end{tabular}%
}
\end{table}

% ============================================================
% PART B: REGRESSION AND SEGMENTATION TASKS (DT5-DT7)
% ============================================================

\begin{table}[H]
\floatconts
{tab:ablations_full_regseg}%
{\caption{Ablation and control results (DT5: MAE; DT6--DT7: Dice;
mean $\pm$ SD over five folds).
Bold indicates the best result.
For controls, $^\dagger$ indicates significantly worse
performance than RADIANT (Holm-corrected $p<0.05$).}}%
{%
\setlength{\tabcolsep}{3pt}
\renewcommand{\arraystretch}{1.15}
\begin{tabular}{@{}lccc@{}}
\toprule
\bfseries Configuration
& \bfseries DT5
& \bfseries DT6
& \bfseries DT7 \\
\midrule

\bfseries RADIANT
& $21.58 \pm 0.42$
& $\mathbf{49.21 \pm 1.67}$
& $\mathbf{34.34 \pm 2.60}$ \\

\midrule
A1: Global pooling
& $24.26 \pm 0.40$
& $48.19 \pm 1.12$
& $33.13 \pm 2.87$ \\

A2: No diversity
& $\mathbf{20.86 \pm 0.28}$
& $48.79 \pm 1.00$
& $34.04 \pm 3.00$ \\

A3: No MIL
& $23.30 \pm 0.24$
& $44.67 \pm 1.24$
& $31.35 \pm 2.96$ \\

A4: No centroid
& $23.60 \pm 0.35$
& $43.24 \pm 1.02$
& $31.58 \pm 3.38$ \\

A5: No anatomy
& $25.56 \pm 0.29$
& $36.98 \pm 1.21$
& $29.35 \pm 2.62$ \\

\midrule
C1: X-ray MIL
& $23.85 \pm 0.26^\dagger$
& $42.57 \pm 0.88^\dagger$
& $33.61 \pm 2.44$ \\

C2: Shuffled anatomy
& $22.60 \pm 0.30^\dagger$
& $48.60 \pm 1.17$
& $34.30 \pm 3.32$ \\

C3: SliceSwAV
& $29.18 \pm 0.28^\dagger$
& $32.51 \pm 1.55^\dagger$
& $24.50 \pm 1.61^\dagger$ \\

C4: SliceRADIANT
& $22.34 \pm 0.36^\dagger$
& $48.71 \pm 0.52$
& $34.31 \pm 2.68$ \\

\bottomrule
\end{tabular}%
}
\end{table}

\subsection{Baselines Significance Analysis}
\label{app:significance}
\begin{table}[H]
%\label{tab:significance}%
\floatconts
{tab:significance}
  {\caption{$\Delta$: difference in fold-mean performance (RADIANT minus reference), 95\% CI (unadjusted) from a paired patient-level bootstrap (10{,}000 resamples). $p$-values are Holm-corrected across the seven tasks. Two-sided $p$-values are computed as $2(b+1)/(B+1)$; $0.0014$ is the minimum attainable Holm-adjusted value.}}%
  {%
  \footnotesize
  \begin{tabular}{llcc}
  \toprule
  \bfseries Task & \bfseries Reference & \bfseries $\Delta$ [95\% CI] & \bfseries $p_{\text{Holm}}$ \\
  \midrule
  \multicolumn{4}{l}{\bfseries ResNet-50 from scratch vs.\ RADIANT-X} \\
  DT1 & RADIANT-X & $+1.15$ [$-1.27$, $+3.54$] & 0.3500 \\
  DT2 & RADIANT-X & $+4.29$ [$+2.82$, $+5.80$] & $0.0014$ \\
  DT3 & RADIANT-X & $+2.33$ [$-0.13$, $+4.95$] & 0.1300 \\
  DT4 & RADIANT-X & $+3.87$ [$+2.43$, $+5.34$] & $0.0014$ \\
  DT5 & RADIANT-X & $-2.58$ [$-2.83$, $-2.35$] & $0.0014$ \\
  DT6 & RADIANT-X & $+5.62$ [$+4.72$, $+6.51$] & $0.0014$ \\
  DT7 & RADIANT-X & $+2.07$ [$+0.59$, $+3.54$] & 0.0180 \\ 
  \midrule
  \multicolumn{4}{l}{\bfseries ViT-B from scratch vs.\ RADIANT-X} \\
  DT1 & RADIANT-X & $+5.42$ [$+2.51$, $+8.27$] & $0.0014$ \\
  DT2 & RADIANT-X & $+6.23$ [$+4.43$, $+8.00$] & $0.0014$ \\
  DT3 & RADIANT-X & $+6.31$ [$+3.59$, $+9.04$] & $0.0014$ \\
  DT4 & RADIANT-X & $+1.84$ [$+0.27$, $+3.42$] & 0.0550 \\
  DT5 & RADIANT-X & $-0.27$ [$-0.51$, $-0.03$] & 0.0600 \\
  DT6 & RADIANT-X & $+9.28$ [$+7.86$, $+10.73$] & $0.0014$ \\ 
  DT7 & RADIANT-X & $+0.52$ [$-0.91$, $+1.95$] & 0.4800 \\
  \midrule
  \multicolumn{4}{l}{\bfseries ResNet-50 (ImageNet init.) vs.\ RADIANT-X} \\
  DT1 & RADIANT-X & $+4.20$ [$+1.88$, $+6.54$] & 0.0014 \\
  DT2 & RADIANT-X & $-0.09$ [$-1.91$, $+1.76$] & 0.9400 \\
  DT3 & RADIANT-X & $+3.32$ [$+0.75$, $+6.00$] & 0.0230 \\
  DT4 & RADIANT-X & $+10.83$ [$+9.16$, $+12.46$] & $0.0014$ \\
  DT5 & RADIANT-X & $-5.67$ [$-5.93$, $-5.42$] & $0.0014$ \\
  DT6 & RADIANT-X & $+5.75$ [$+4.69$, $+6.85$] & $0.0014$ \\
  DT7 & RADIANT-X & $+5.67$ [$+3.80$, $+7.58$] & $0.0014$ \\
  \midrule
  \multicolumn{4}{l}{\bfseries ViT-B (DINOv3 init.) vs.\ RADIANT-X} \\
  DT1 & RADIANT-X & $+2.94$ [$+0.94$, $+4.91$] & 0.0390 \\
  DT2 & RADIANT-X & $+7.39$ [$+5.69$, $+9.02$] & $0.0014$ \\
  DT3 & RADIANT-X & $+3.80$ [$+0.98$, $+6.53$] & 0.0532 \\
  DT4 & RADIANT-X & $+10.56$ [$+8.91$, $+12.23$] & $0.0014$ \\
  DT5 & RADIANT-X & $-0.25$ [$-0.39$, $-0.12$] & 0.0014 \\
  DT6 & RADIANT-X & $+1.92$ [$+0.98$, $+2.86$] & 0.0014 \\
  DT7 & RADIANT-X & $+4.81$ [$+3.59$, $+6.04$] & $0.0014$ \\
  \midrule
  \multicolumn{4}{l}{\bfseries ViT-B (DINOv3 init.) vs.\ best off-the-shelf model} \\
  DT1 & DINOv3 & $+1.66$ [$-0.33$, $+3.64$] & 0.3300 \\
  DT2 & DINOv2 & $+2.54$ [$+0.91$, $+4.13$] & 0.0060 \\ 
  DT3 & DINOv3 & $+0.10$ [$-2.29$, $+2.67$] & 0.7600 \\ 
  DT4 & SKELEX & $+8.78$ [$+7.13$, $+10.44$] & $0.0014$ \\
  DT5 & DINOv3 & $-0.80$ [$-0.95$, $-0.64$] & $0.0014$ \\
  DT6 & SKELEX & $+0.74$ [$-0.51$, $+1.99$] & 0.7600 \\
  DT7 & DINOv2 & $+2.50$ [$+1.15$, $+3.86$] & 0.0014 \\
  \bottomrule
  \end{tabular}
  }
\end{table}

\subsection{Controls Significance Analysis}
\label{app:significance_controls}

\begin{table}[H]
\floatconts
{tab:significance_controls}%
{\caption{Paired significance tests comparing RADIANT (ResNet-50, trained from scratch) against four controls. $\Delta$: difference in fold-mean performance (RADIANT minus reference), with 95\% CI (unadjusted) from a paired patient-level bootstrap (10{,}000 resamples). $p$-values are Holm-corrected across the seven tasks of each comparison. Two-sided $p$-values are computed as $2(b+1)/(B+1)$; $0.0014$ is the minimum attainable Holm-adjusted value.}}%
{%
\footnotesize
\begin{tabular}{llcc}
\toprule
\bfseries Task
& \bfseries Reference
& \bfseries $\Delta$ [95\% CI]
& \bfseries $p_{\text{Holm}}$ \\
\midrule

\multicolumn{4}{l}{\bfseries RADIANT vs.\ C1} \\
DT1 & C1 & $+1.86$ [$-0.61$, $+4.34$] & 0.2812 \\
DT2 & C1 & $+5.43$ [$+3.80$, $+7.07$] & 0.0014 \\
DT3 & C1 & $+6.17$ [$+3.23$, $+9.16$] & 0.0014 \\
DT4 & C1 & $+1.27$ [$-0.23$, $+2.72$] & 0.2640 \\
DT5 & C1 & $-2.27$ [$-2.52$, $-2.03$] & 0.0014 \\
DT6 & C1 & $+6.64$ [$+5.64$, $+7.66$] & 0.0014 \\
DT7 & C1 & $+0.73$ [$-0.79$, $+2.27$] & 0.3434 \\

\midrule
\multicolumn{4}{l}{\bfseries RADIANT vs.\ C2} \\
DT1 & C2 & $+3.63$ [$+1.39$, $+5.94$] & 0.0056 \\
DT2 & C2 & $+3.06$ [$+1.51$, $+4.64$] & 0.0014 \\
DT3 & C2 & $+4.38$ [$+1.73$, $+7.13$] & 0.0056 \\
DT4 & C2 & $+2.85$ [$+1.31$, $+4.40$] & 0.0014 \\
DT5 & C2 & $-1.02$ [$-1.24$, $-0.79$] & 0.0014 \\
DT6 & C2 & $+0.61$ [$-0.23$, $+1.48$] & 0.3048 \\
DT7 & C2 & $+0.04$ [$-1.45$, $+1.54$] & 0.9445 \\

\midrule
\multicolumn{4}{l}{\bfseries RADIANT vs.\ C3} \\
DT1 & C3 & $+5.39$ [$+2.89$, $+7.86$] & 0.0014 \\
DT2 & C3 & $+12.10$ [$+10.29$, $+13.92$] & 0.0014 \\
DT3 & C3 & $+13.80$ [$+10.59$, $+16.98$] & 0.0014 \\
DT4 & C3 & $+15.03$ [$+13.28$, $+16.74$] & 0.0014 \\
DT5 & C3 & $-7.60$ [$-7.95$, $-7.25$] & 0.0014 \\
DT6 & C3 & $+16.70$ [$+15.48$, $+17.89$] & 0.0014 \\
DT7 & C3 & $+9.84$ [$+8.09$, $+11.63$] & 0.0014 \\

\midrule
\multicolumn{4}{l}{\bfseries RADIANT vs.\ C4} \\
DT1 & C4 & $+3.56$ [$+1.25$, $+5.90$] & 0.0136 \\
DT2 & C4 & $+2.69$ [$+1.11$, $+4.31$] & 0.0050 \\
DT3 & C4 & $+2.33$ [$-0.09$, $+4.76$] & 0.1818 \\
DT4 & C4 & $+3.12$ [$+1.58$, $+4.63$] & 0.0024 \\
DT5 & C4 & $-0.76$ [$-0.97$, $-0.55$] & 0.0014 \\
DT6 & C4 & $+0.50$ [$-0.32$, $+1.31$] & 0.4532 \\
DT7 & C4 & $0.03$ [$-1.52$, $+1.50$] & 0.9855 \\

\bottomrule
\end{tabular}
}
\end{table}

\section{Additional Results}
\label{app:additional_results}

\subsection{Scaling with Pretraining Data}

We train SwAV, DINOv2, and RADIANT using 25\%, 50\%, 75\%, and 100\% of their available pretraining data; for RADIANT, the same fraction is applied to both modalities. All models use the same downstream protocol. Figure~\ref{fig:data_efficiency} shows that RADIANT performs best on regression and segmentation at every fraction and on classification from 50\% onward. At 50\%, it nearly matches full-data DINOv2 on fracture classification and exceeds both full-data baselines on regression and segmentation. These results show that the benefit of MRI persists across dataset sizes. Because RADIANT uses two modalities, this analysis measures within-method scaling rather than equal-sample or equal-compute efficiency.

\begin{figure}[H]
\floatconts
  {fig:data_efficiency}%
  {\caption{Scaling with pretraining data. Each percentage denotes the fraction of the corresponding method's available pretraining data. For RADIANT, the same fraction is applied to the X-ray and MRI datasets. Points show the mean across five folds, and error bars indicate one standard deviation.}}%
  {\includegraphics[width=\textwidth]{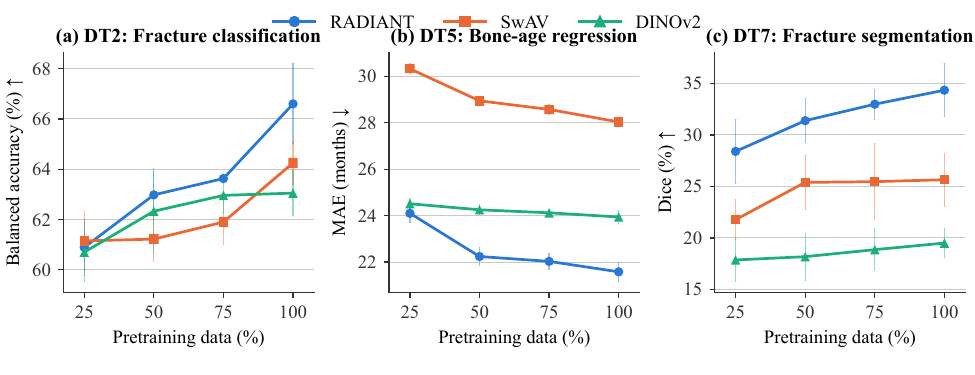}}
\end{figure}

\subsection{Sensitivity to the Number of Projections}
\label{app:projection_sensitivity}
The number of MRI projections was selected through the pretraining hyperparameter search using the held-out pretraining validation set; no downstream labels or test results were used for this choice. The selected configuration uses $n=8$ projections. To examine sensitivity, we retrained RADIANT with $n\in\{1,2,4,8,16\}$ and evaluated the representations on DT2, DT5, and DT7 (Table~\ref{tab:projection_sensitivity}).

\begin{table}[H]
\floatconts
  {tab:projection_sensitivity}%
  {\caption{Sensitivity to the number of MRI projections. Values are mean $\pm$ standard deviation across five folds.}}%
  {%
  \small
  \setlength{\tabcolsep}{8pt}
  \renewcommand{\arraystretch}{1.1}
  \footnotesize
  \begin{tabular}{lccc}
  \toprule
  \bfseries Projections
  & \bfseries DT2 Bal Acc
  & \bfseries DT5 MAE
  & \bfseries DT7 Dice \\
  \midrule
  $n=1$
  & $65.39 \pm 3.07$
  & $22.26 \pm 0.42$
  & $32.50 \pm 2.45$ \\
  $n=2$
  & $64.06 \pm 1.27$
  & $22.80 \pm 0.39$
  & $33.08 \pm 2.19$ \\
  $n=4$
  & $63.49 \pm 4.48$
  & $21.87 \pm 0.27$
  & $33.35 \pm 2.65$ \\
  $\mathbf{n=8}$
  & $\mathbf{66.60 \pm 1.61}$
  & $\mathbf{21.58 \pm 0.42}$
  & $\mathbf{34.34 \pm 2.60}$ \\
  $n=16$
  & $65.55 \pm 1.89$
  & $21.63 \pm 0.38$
  & $34.27 \pm 2.38$ \\
  \bottomrule
  \end{tabular}
  }
\end{table}

\subsection{End-to-End Fine-Tuning}
\label{app:fine_tuning}

We complement the frozen-encoder evaluation by fine-tuning the complete encoder and downstream head on DT2, DT5, and DT7. We use the same five-fold splits, preprocessing, heads, and evaluation metrics as in the frozen-encoder experiments. Table~\ref{tab:fine_tuning} shows that RADIANT with DINOv3 initialization achieves the highest mean performance on every task.

\begin{table}[H]
\floatconts
  {tab:fine_tuning}%
  {\caption{End-to-end fine-tuning. Values are mean $\pm$ standard deviation across five folds. Bold: best result among models pretrained from scratch on our data; bold and underlined: best overall result.}}%
  {%
  \small
  \setlength{\tabcolsep}{10pt}
  \renewcommand{\arraystretch}{1.1}
  \footnotesize
  \begin{tabular*}{\textwidth}
    {@{\extracolsep{\fill}}llccc@{}}
  \toprule
  \bfseries Model
  & \bfseries Architecture
  & \bfseries DT2 Bal Acc
  & \bfseries DT5 MAE
  & \bfseries DT7 Dice \\
  \midrule

  \multicolumn{5}{l}{\bfseries Pretrained from scratch on our data} \\
  SwAV
  & ResNet-50
  & $73.49 \pm 4.08$
  & $10.23 \pm 0.30$
  & $30.13 \pm 3.09$ \\
  DINOv2
  & ViT-B
  & $65.78 \pm 1.70$
  & $13.99 \pm 0.25$
  & $25.67 \pm 1.74$ \\
  RADIANT
  & ResNet-50
  & $76.79 \pm 2.38$
  & $\mathbf{9.73 \pm 0.16}$
  & $\mathbf{43.65 \pm 2.10}$ \\
  RADIANT
  & ViT-B
  & $\mathbf{77.10 \pm 2.97}$
  & $13.57 \pm 1.00$
  & $35.62 \pm 3.19$ \\

  \midrule
  \multicolumn{5}{l}{\bfseries Off-the-shelf pretrained models} \\
  DINOv3
  & ViT-B
  & $76.13 \pm 5.59$
  & $11.49 \pm 1.46$
  & $51.56 \pm 1.55$ \\
  SKELEX
  & ViT-L
  & $80.23 \pm 1.99$
  & $10.36 \pm 1.99$
  & $48.98 \pm 1.40$ \\

  \midrule
  \multicolumn{5}{l}{\bfseries RADIANT with pretrained initialization} \\
  RADIANT (ImageNet init.)
  & ResNet-50
  & $82.39 \pm 1.40$
  & $9.31 \pm 0.18$
  & $55.11 \pm 2.10$ \\
  RADIANT (DINOv3 init.)
  & ViT-B
  & \underline{$\mathbf{83.07 \pm 4.93}$}
  & \underline{$\mathbf{8.02 \pm 0.16}$}
  & \underline{$\mathbf{57.80 \pm 3.35}$} \\
  \bottomrule
  \end{tabular*}
  }
\end{table}

\end{document}